\documentclass[10pt,twocolumn,letterpaper]{article}

\usepackage{wacv}              % To produce the CAMERA-READY version
\definecolor{wacvblue}{rgb}{0.21,0.49,0.74}
\newcommand{\myparagraph}[1]{\smallskip\noindent\textbf{#1}}
\usepackage[pagebackref,breaklinks,colorlinks,allcolors=wacvblue]{hyperref}

\def\wacvPaperID{265} % *** Enter the WACV Paper ID here
\def\confName{WACV}
\def\confYear{2027}

\title{CellUDA: Unsupervised Domain Adaptation for Cell Classification in Histopathology}

\author{
Haipeng Zhao$^{1}$ \quad Shahira Abousamra$^{2}$ \quad Meilong Xu$^{1}$ \\
Aniruddha Ganguly$^{1}$ \quad Michael L. Miller$^{3}$ \quad Chao Chen$^{1}$ \\[2pt]
{\normalsize $^{1}$Stony Brook University \quad $^{2}$Stanford University \quad $^{3}$Columbia University} \\[2pt]
{\tt\small $^{1}$\{haipeng.zhao, chao.chen.1\}@stonybrook.edu, \ $^{1}$\{meixu, aniganguly\}@cs.stonybrook.edu,} \\
{\tt\small $^{2}$sabousamra@stanford.edu, \ $^{3}$mlm2326@cumc.columbia.edu}
}

\begin{document}
\maketitle
\begin{abstract}
Deep learning has enabled large-scale cell segmentation and classification in hematoxylin and eosin (H\&E) images. However, these models, particularly their cell classification performance, often degrade under domain shift. While supervised fine-tuning can mitigate this issue, it requires costly pathologist annotations. To address this limitation, we propose a lightweight unsupervised domain adaptation (UDA) framework, \textbf{\textit{CellUDA}}, to improve cross-dataset cell classification. Built upon the mean-teacher paradigm, our method operates directly on cell-instance embeddings, introducing embedding space augmentations and a pseudo-label filtering strategy for selective consistency-weighted learning. These ideas enable more robust domain adaptation with minimal computational overhead and no additional annotations in the new domain. We evaluate our approach on multiple public benchmarks, including CoNSeP, BRCA-M2C, and PanopTILs. Across diverse transfer settings, CellUDA improves macro-F1 score by up to 5.6\% over the best baseline, while at the same time speeding up training by at least 5$\times$ and reducing peak GPU memory usage by 10--40 GB compared with other UDA baselines. Our code is available at \url{https://github.com/hp10086/CellUDA}.
\end{abstract}
    
\section{Introduction}
\label{sec:intro}
With deep learning techniques~\cite{Kirillov_2023_ICCV,dosovitskiy2021an}, state-of-the-art (SoTA) methods, such as CellViT++~\cite{horst2026cellvit++}, achieve strong nuclei segmentation and cell classification performance on H\&E images. However, these models exhibit substantial performance degradation, particularly in cell classification, when applied to different domains, such as different tissue types or new cohorts. This is due to domain gaps caused by differences in tissue types, processing protocols, staining variations, scanner hardware, and color calibration factors that can significantly alter the appearance of the same cell type across datasets. 

Ideally, this is addressed through supervised fine-tuning or retraining on the target domain. However, this approach requires high-quality annotations from expert pathologists, which are both scarce and prohibitively expensive in clinical settings. On the other hand, unsupervised domain adaptation (UDA) presents a more practical alternative that enables model adaptation from labeled source domains to unlabeled target domains; this is much more realistic for real-world digital pathology deployment.

Despite the success of UDA in general computer vision \cite{wilson2020survey}, 
its application to histopathology cell classification remains underexplored. Existing methods~\cite{reith2025selfadapt} primarily target nuclei segmentation rather than classification. CAPL-Net~\cite{li2022domain} explores UDA for joint segmentation and classification, combining category-aware feature alignment with pseudo-label self-training. Its class-wise alignment strategy assumes the source- and target-domain features from the same cell type are sufficiently similar for distribution alignment to be effective. The limitation of such feature-alignment methods is that cells of the same type may exhibit substantial morphological and appearance variations across different domains or cohorts. Rather than forming compact clusters, these cell types often organize into multiple context-dependent subclusters within the feature space. Under significant domain shifts, explicit alignment of such heterogeneous distributions risks distorting the discriminative embedding structure, affecting domain transfer performance. 

\begin{figure*}[!htbp] 
 \centering 
 \includegraphics[width=\textwidth]{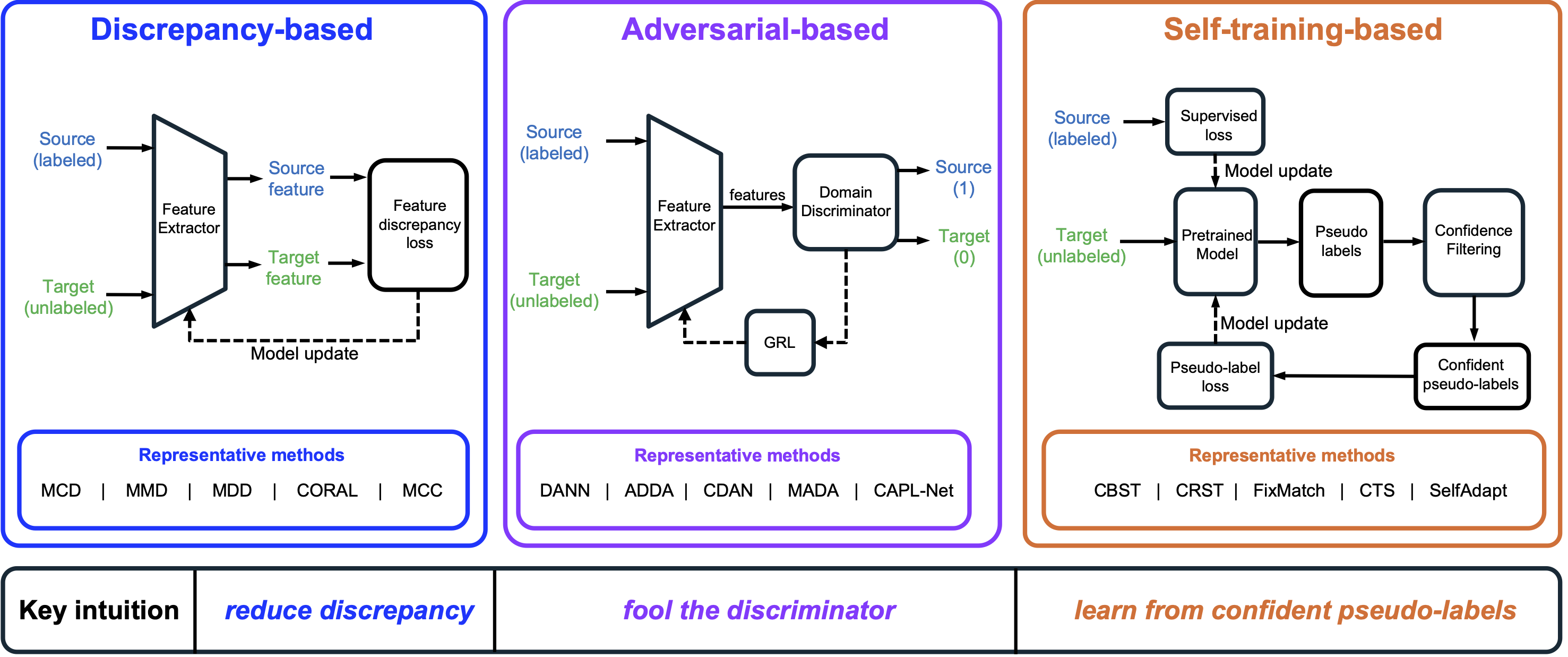} \caption{Overview of the main unsupervised domain adaptation paradigms. Discrepancy-based methods reduce domain shift by minimizing the discrepancy between source and target domains. Early approaches mainly constrain statistical properties of learned representations~\cite{long2015learning, coral}. Later methods instead align classifier outputs or decision boundaries~\cite{saito2018maximum, MDD, MCC}. 
 Adversarial-based methods introduce a domain discriminator to distinguish source and target features. The feature extractor is optimized adversarially to confuse the discriminator and learn domain-invariant representations~\cite{ganin2016domain,tzeng2017adversarial,CADA,MADA,li2022domain}. Self-training-based methods exploit unlabeled target samples by generating pseudo-labels. Reliable pseudo-labels are selected and used to iteratively adapt the model~\cite{lee2013pseudo,Zou_2018_ECCV,zou2019confidence,fixmatch,mixmatch,mei2020instance,zhao2024unsupervised}.} 
 \label{fig:uda_paradigms} 
\end{figure*}
 
To address these limitations, we propose to avoid explicit cross-domain feature alignment. Our proposed approach, CellUDA, preserves the geometric structure 
of pretrained embeddings. It adapts the decision boundary through reliability-aware pseudo-label supervision. One reason we believe the feature embedding geometry does not need too much adaptation is that state-of-the-art cell segmentation models~\cite{horst2026cellvit++} demonstrate relatively robust transfer performance across domains. Thus, cell morphological features are relatively stable. We focus adaptation efforts on the more domain-sensitive classification component. Our method yields a lightweight, plug-and-play module that integrates seamlessly with existing SoTA backbones.

Our main contributions are summarized as follows:
\begin{itemize}
    \item We introduce CellUDA, a novel lightweight UDA framework specifically designed for cross-domain cell classification that operates on embedding space without explicit feature alignment.
    \item We propose embedding-level augmentation and consistency-weighted pseudo-labeling strategies that improve adaptation robustness while maintaining computational efficiency.
    \item We demonstrate consistent improvements across multiple benchmarks and transfer settings, achieving up to 5.6\% macro-F1 improvement while reducing training time by 5$\times$ and GPU memory by 10--40 GB compared to existing methods.
\end{itemize}

\section{Related Work}
\label{sec:related_works}

\begin{figure*}[!htbp]
    \centering
    \includegraphics[width=\textwidth]{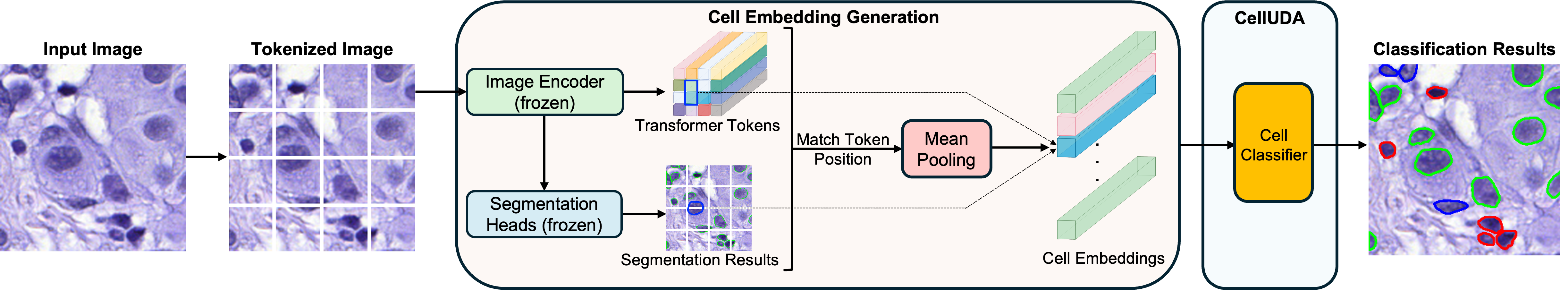}
    \caption{Overview of the proposed pipeline. The input image is processed by an image encoder to generate transformer tokens. The transformer tokens are passed through frozen segmentation heads to obtain cell instance masks. The predicted segmentation masks are used to associate transformer tokens with individual cell instances, and the matched tokens are aggregated through mean pooling to generate cell embeddings. These cell embeddings are fed into CellUDA, which performs unsupervised domain adaptation through embedding-level self-training using unlabeled target-domain cells. The adapted classifier outputs the final cell-type predictions.}
    \label{fig:overview}
\end{figure*}

\myparagraph{Nuclei Segmentation and Classification in Histopathology.}
Deep learning has driven rapid advances in automated nuclei analysis. Instance segmentation methods range from star-convex polygon detectors~\cite{schmidt2018cell} and gradient-flow models~\cite{stringer2025cellpose3, stringer2021cellpose} to foundation-model-based approaches such as CellSAM and PathoSAM~\cite{israel2025cellsam,pathosam}. For joint segmentation and classification, HoVer-Net~\cite{graham2019hover} introduced horizontal--vertical distance maps with a coupled classification branch, while CellViT~\cite{horst2024cellvit} leveraged pretrained Vision Transformers to achieve state-of-the-art performance on PanNuke~\cite{gamper2019pannuke}.
CellViT++~\cite{horst2026cellvit++} further \emph{decouples} segmentation from classification: a foundation-model encoder produces per-cell instance embeddings, and a lightweight external head classifies them independently. This modular design enables reusing the frozen segmentation backbone while adapting only the classifier, a property that CellUDA directly exploits.
Large-scale benchmarks, including CoNSeP~\cite{graham2019hover}, BRCA-M2C~\cite{abousamra2023topology, abousamra2021MCSpatNet}, and PanopTILs~\cite{liu2024panoptic}, expose the diversity of tissue types, staining protocols, and annotation practices that give rise to domain shift.

\myparagraph{Unsupervised Domain Adaptation.} 
UDA transfers a model from a labeled source domain to an unlabeled target domain under distribution shift~\cite{ben2010theory}. As shown in Figure~\ref{fig:uda_paradigms}, most UDA methods can be divided into three main categories: discrepancy-based, adversarial-based, and self-training-based approaches. 
Adversarial methods learn domain-invariant features via gradient reversal~\cite{ganin2016domain}, discriminative alignment~\cite{tzeng2017adversarial}, and class-conditional adversarial strategies~\cite{CADA,MADA}, while discrepancy-based approaches constrain feature-level statistics~\cite{long2015learning, coral} or minimize classifier discrepancy~\cite{saito2018maximum, MDD, MCC}.
Self-training methods use high-confidence predictions as supervision: pseudo-labeling~\cite{lee2013pseudo} provides the conceptual basis, extended by class-balanced selection~\cite{Zou_2018_ECCV}, confidence regularization~\cite{zou2019confidence}, consistency-based strategies~\cite{fixmatch, mixmatch}, and instance-adaptive refinement~\cite{mei2020instance,zhao2024unsupervised}. 

In histopathology, domain shifts are particularly challenging due to variations in tissue type, staining protocol, scanner hardware, and annotation practice~\cite{tellez2019quantifying}.
Foundation models, e.g., Segment Anything (SAM)~\cite{Kirillov_2023_ICCV}, UNI~\cite{chen2024towards}, CONCH~\cite{lu2024visual}, and Virchow~\cite{vorontsov2024virchow}, improve domain robustness through large-scale pretraining, yet residual gaps persist for fine-grained cell classification under cross-tissue transfer. Stain normalization~\cite{vahadane2016structure,shaban2019staingan} mitigates color shift but does not address morphological or compositional differences.  

Prior UDA work in pathology has addressed a range of nuclei-related tasks: SelfAdapt~\cite{reith2025selfadapt} introduced source-free UDA for Cellpose using teacher-student consistency and label-free stopping, while ACTIS~\cite{rumberger2023actis} developed semi-supervised consistency training for instance segmentation. For nuclei-level tasks, CAPL-Net~\cite{li2022domain} proposed a hybrid UDA framework for joint nuclei instance segmentation and classification, by combining category-aware feature alignment with self-training. CTS~\cite{WU2025107763} enhances cross-domain nuclei detection and classification through teacher-student collaboration. Wang~et~al.~\cite{wang2023cross} proposed graph-based nuclei feature alignment for cross-domain nuclei detection.

However, existing UDA approaches applied to pathology remain limited for fine-grained cell classification. DANN~\cite{ganin2016domain} and CAPL-Net~\cite{li2022domain} rely on explicit feature alignment, while CTS~\cite{WU2025107763} combines adversarial alignment with teacher-student self-training; all require feature-extractor updates, increasing computational cost and potentially altering class-discriminative embedding geometry.

Our method, CellUDA, specifically targets cell classification under domain shift by keeping the pretrained image encoder frozen and performing embedding-level self-training directly on pre-extracted cell embeddings. This design avoids explicit cross-domain feature alignment, preserves the geometry of the pretrained embedding space, and substantially reduces computational overhead. In addition, consistency-aware sample weighting limits the influence of unreliable pseudo-labels.
\begin{figure*}[!htbp]
    \centering
    \includegraphics[width=0.7\textwidth]{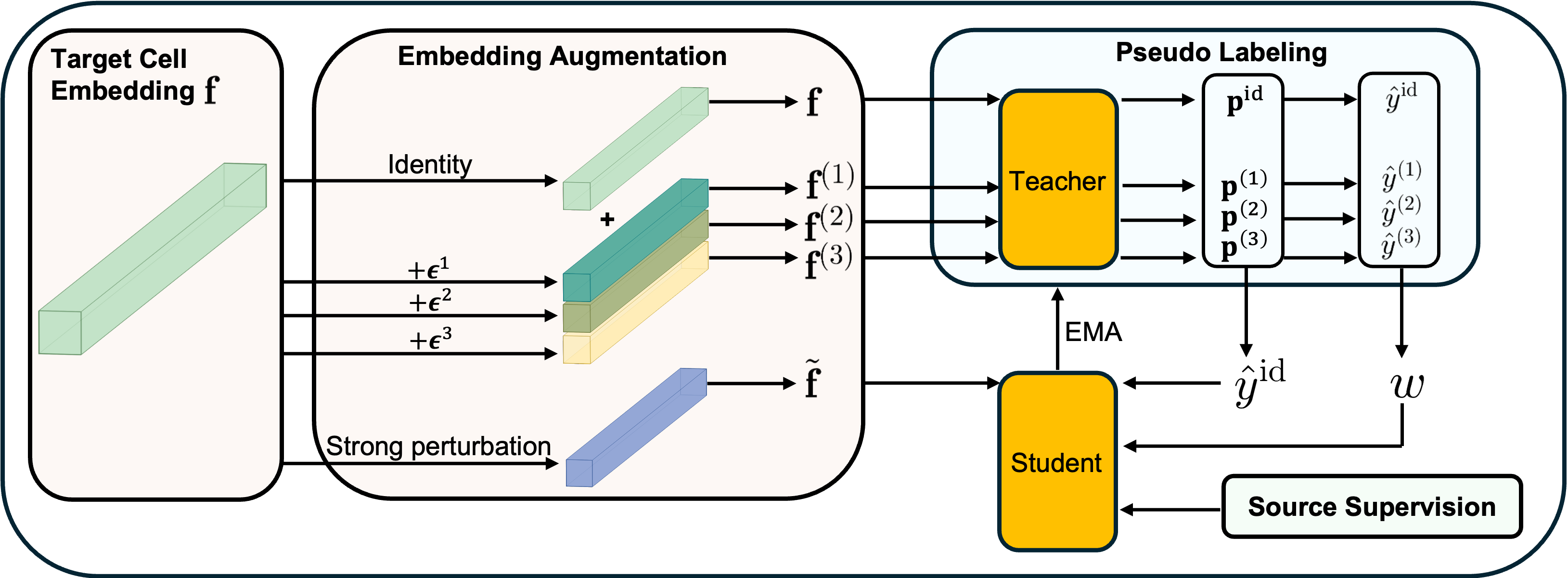}
    \caption{Overview of CellUDA.
    For a target-domain cell embedding $\mathbf f$, we construct one identity view $\mathbf f$, $T$ weakly augmented views $\{\mathbf f^{(k)}\}_{k=1}^T$ by adding Gaussian noise $\{\epsilon^{k}\}_{k=1}^T$ in the embedding space, and one strongly augmented view $\tilde{\mathbf f}$ using a strong perturbation.
    The identity and weakly augmented views are fed into the teacher network to produce softmax predictions $\mathbf p^{\mathrm{id}}$ and $\{\mathbf p^{(k)}\}_{k=1}^T$, with corresponding pseudo-labels $\hat y^{\mathrm{id}}$ and $\{\hat y^{(k)}\}_{k=1}^T$.
    These predictions are used to generate the consistency weight $w$ based on agreement with the identity-view prediction.
    The strongly augmented embedding $\tilde{\mathbf f}$ is passed to the student, and the student is optimized using pseudo-label $\hat y^{\mathrm{id}}$ weighted by $w$. In parallel, source supervision is provided by the ground-truth labels of the source embeddings. The student is jointly optimized using the source supervised loss and the weighted target pseudo-label loss.}
    \label{fig:uda}
\end{figure*}

\section{Method}
\label{sec:method}

\subsection{Method Overview}
\label{sec:overview}

CellUDA is a lightweight unsupervised domain adaptation framework that operates on the frozen embedding space. 
The key insight behind CellUDA is that cell classification failures under domain shift primarily stem from decision boundary misalignment rather than poor feature representations. Modern segmentation models like CellViT++ learn robust visual features through large-scale pretraining, making their embeddings relatively stable across domains (see empirical evidence in the supplementary material). However, the classification boundaries learned on source data often fail to generalize to target domains where cell appearances differ due to tissue types, staining variations, or imaging protocols.

Based on this observation, CellUDA freezes the feature extraction pipeline and focuses adaptation efforts solely on the classification component, as illustrated in Figure~\ref{fig:overview}. We extract and freeze embeddings using a robust segmentation model, such as CellViT++-SAM-H. 

As shown in Figure~\ref{fig:uda}, we employ the \emph{Mean Teacher} framework~\cite{tarvainen2017mean} with two key innovations: embedding-space augmentation and consistency-weighted pseudo-labeling. This approach preserves pretrained embedding geometry while adapting decision boundaries through reliable self-training.

\subsection{Cell-Instance Embedding Generation}
\label{sec:embedding_generation}
CellUDA operates at the level of cell-instance embeddings, where a cell-instance embedding is a feature vector representing an individual cell. Given an input H\&E image, the frozen segmentation model processes it through two parallel pathways: (1) the image encoder produces transformer tokens capturing rich visual features, and (2) the segmentation heads predict nuclei instance masks identifying individual cell locations. Each predicted mask is used to associate spatially corresponding transformer tokens with a specific cell. The associated tokens are then mean-pooled to obtain the cell-instance embedding $\mathbf{f}_i \in \mathbb{R}^d$ for cell $i$. This process is illustrated in Figure~\ref{fig:overview}.

\subsection{Embedding-Space Augmentation}
\label{sec:embedding_aug}

Standard image-level augmentation requires repeated forward passes through expensive foundation models, making adaptation computationally prohibitive. We instead perform augmentation directly in embedding space for efficiency.

Given an embedding $\mathbf f_i \in \mathbb{R}^d$, we obtain a Gaussian-perturbed view as $\mathbf f_i' = \mathbf f_i + \boldsymbol{\epsilon}_i$, with $\boldsymbol{\epsilon}_i \sim \mathcal{N}(\mathbf 0,\Sigma(\kappa))$, where the covariance is scaled by the per-dimension value range $\mathbf r\in\mathbb{R}^d$ and noise intensity parameter $\kappa>0$, i.e., $\Sigma(\kappa) = \kappa^2\,\mathrm{diag}(r_1^2,\ldots,r_d^2)$. 
Here $\kappa$ is used to control the strength of perturbation. Particularly, we have a $\kappa_w$ for weak augmentation (small noise), and $\kappa_s$ for strong augmentation 
(large noise). 

We generate $T$ weakly augmented views $\{\mathbf f_i^{(k)}\}_{k=1}^T$, each of which is passed to the teacher network. For each view, we sample a Gaussian noise with $\kappa=\kappa_w$. Additionally, we construct one strongly augmented view $\tilde{\mathbf f}_i$ by randomly applying either (i) strong Gaussian noise with $\kappa=\kappa_s$ or (ii) feature dropout, where each embedding dimension is independently zeroed with probability $\kappa_s$. Thus, $\kappa_s$ serves as a unified hyperparameter controlling the intensity of strong augmentation across perturbation types.

\subsection{Reliability-Aware Pseudo-Labeling}
\label{sec:pseudo_label}

To mitigate confirmation bias arising from noisy pseudo-labels, we employ a two-stage filtering strategy: first using a confidence threshold to select reliable pseudo-labels, then assigning consistency-based weights to determine how reliably each cell instance contributes to teacher-student training.

\myparagraph{Confidence-Based Selection.} We apply a hard confidence threshold $\tau$ to the teacher prediction from the identity view. Specifically, the identity-view pseudo-label $\hat{y}_i^{id}$ is used for student training only when $\max_c p_{i,c}^{id} > \tau$, where $p_{i,c}^{id}$ is the teacher's softmax probability for class $c$.

\myparagraph{Consistency-Based Weighting.} For selected instances, each cell's weight $w_i$ is determined by the agreement rate between predictions over $T$ weakly augmented embeddings $\{\hat{y}_i^{(k)}\}_{k=1}^T$ and the identity embedding prediction $\hat{y}_i^{id}$. We set $w_i = 0$ when the agreement rate falls below 0.5, effectively filtering out highly inconsistent instances where a majority of weakly augmented views disagree with the identity-view prediction. Such instances are more likely to correspond to pseudo-label noise. For remaining instances, we weight them by their agreement rate. When $T = 1$, this scheme degenerates to binary weights.

\begin{table*}[!htbp]
\caption{Per-class and macro F1 scores for each transfer setting. 
We report results for source-supervised zero-shot evaluation on the target domain (zero-shot), unsupervised target-domain adaptation using DANN~\cite{ganin2016domain}, CTS~\cite{WU2025107763}, CAPL-Net~\cite{li2022domain}, and CellUDA, and target-supervised training (fully supervised).
} 

\label{tab:table1}
\centering
\small
\begin{tabular}{cc|c |c|c|c|c}
\toprule
Source & Target & Strategy & Lymphocytes & Tumor/Epithelial & All others & Macro \\
\midrule
 &  & Zero-shot        & 0.560$\pm$0.021 & 0.865$\pm$0.009 & 0.641$\pm$0.014 & 0.689$\pm$0.008 \\
 &  & DANN        & 0.340$\pm$0.141 & 0.686$\pm$0.265 & 0.377$\pm$0.228 & 0.468$\pm$0.158 \\
CoNSeP & BRCA-M2C & CTS    & \textbf{0.637$\pm$0.025} & 0.817$\pm$0.054 & 0.599$\pm$0.044 & 0.684$\pm$0.036  \\
 &  & CAPL-Net    & 0.342$\pm$0.035 & 0.682$\pm$0.072 & 0.379$\pm$0.030 & 0.468$\pm$0.026  \\
 &  & CellUDA        & 0.615$\pm$0.013 & \textbf{0.894$\pm$0.005} & \textbf{0.654$\pm$0.005} & \textbf{0.721$\pm$0.005} \\
\midrule
BRCA-M2C & BRCA-M2C & Fully supervised & 0.654$\pm$0.015 & 0.900$\pm$0.005 & 0.672$\pm$0.016 & 0.742$\pm$0.006 \\
\midrule
 &  & Zero-shot        & 0.734$\pm$0.006 & 0.844$\pm$0.052 & 0.740$\pm$0.151 & 0.773$\pm$0.020 \\
 &  & DANN        & 0.348$\pm$0.203 & 0.538$\pm$0.188 & 0.340$\pm$0.262 & 0.409$\pm$0.152 \\
BRCA-M2C & CoNSeP & CTS        & 0.725$\pm$0.026 & 0.799$\pm$0.058 & 0.636$\pm$0.089 & 0.720$\pm$0.043  \\
 &  & CAPL-Net        & -- & -- & -- &--  \\
 &  & CellUDA        & \textbf{0.760$\pm$0.003} & \textbf{0.919$\pm$0.002} & \textbf{0.769$\pm$0.004} & \textbf{0.816$\pm$0.002} \\ 
\midrule
CoNSeP & CoNSeP & Fully supervised & 0.783$\pm$0.012 & 0.948$\pm$0.008 & 0.849$\pm$0.008 & 0.860$\pm$0.002 \\
\midrule
 &  & Zero-shot        & 0.697$\pm$0.005 & 0.921$\pm$0.007 & \textbf{0.809$\pm$0.008} & 0.809$\pm$0.003 \\
 &  & DANN        & 0.281$\pm$0.253 & 0.677$\pm$0.146 & 0.312$\pm$0.329 & 0.424$\pm$0.158 \\
PanopTILs & CoNSeP & CTS        & 0.707$\pm$0.044 & 0.832$\pm$0.029 & 0.699$\pm$0.019 & 0.746$\pm$0.009  \\
 &  & CAPL-Net        & 0.196$\pm$0.170 & 0.507$\pm$0.155 & 0.542$\pm$0.095 & 0.415$\pm$0.107  \\
 &  & CellUDA        & \textbf{0.764$\pm$0.003} & \textbf{0.939$\pm$0.005} & 0.808$\pm$0.009 & \textbf{0.837$\pm$0.005} \\
\midrule
CoNSeP & CoNSeP & Fully supervised & 0.783$\pm$0.012 & 0.948$\pm$0.008 & 0.849$\pm$0.008 & 0.860$\pm$0.002 \\
\midrule
 &  & Zero-shot        & 0.785$\pm$0.009 & 0.844$\pm$0.011 & 0.577$\pm$0.021 & 0.735$\pm$0.010 \\
 &  & DANN        & 0.163$\pm$0.246 & 0.588$\pm$0.242 & 0.487$\pm$0.076 & 0.413$\pm$0.164 \\
CoNSeP & PanopTILs & CTS        & 0.759$\pm$0.052 & 0.775$\pm$0.050 & \textbf{0.620$\pm$0.003} & 0.718$\pm$0.029  \\
 &  & CAPL-Net        & 0.165$\pm$0.233 & 0.371$\pm$0.306 & 0.328$\pm$0.036 & 0.288$\pm$0.161  \\
 &  & CellUDA        & \textbf{0.805$\pm$0.002} & \textbf{0.864$\pm$0.003} & 0.576$\pm$0.007 & \textbf{0.748$\pm$0.004} \\
\midrule
PanopTILs & PanopTILs & Fully supervised & 0.791$\pm$0.011 & 0.888$\pm$0.002 & 0.641$\pm$0.007 & 0.773$\pm$0.004 \\
\bottomrule
\end{tabular}
\end{table*}

\myparagraph{Complementary Reliability Measures.} 
The two criteria, confidence and consistency,  provide complementary measures of pseudo-label reliability.
Confidence reflects the teacher's certainty in its identity-view prediction, whereas consistency reflects the robustness of that prediction to weak perturbations. In other words, a prediction should be both confident and stable to be considered reliable.
Moreover, together they impose an \emph{\textbf{easy-to-hard training schedule}}. At the early stage of self-training, the student is optimized mainly using reliable and easy target instances, which reduces the impact of pseudo-label noise and alleviates confirmation bias. As teacher predictions become more stable, more informative target instances contribute to the training, leading to better adaptation performance.

\myparagraph{Training Objective.}
The student is jointly trained on labeled source and pseudo-labeled target embeddings, thus balancing source knowledge preservation and target adaptation:
\begin{equation}
\begin{aligned}
\mathcal{L}_{\mathrm{src}} &= \frac{1}{|\mathcal{B}_{\mathrm{src}}|} \sum_{i \in \mathcal{B}_{\mathrm{src}}}
\mathrm{CE}(\mathbf{p}_i^{\mathrm{src}}, y_i^{\mathrm{src}}), \\
\mathcal{L}_{\mathrm{tgt}} &= \frac{1}{|\mathcal{B}_{\mathrm{tgt}}|} \sum_{i \in \mathcal{B}_{\mathrm{tgt}}} w_i\,\mathrm{CE}(\mathbf{p}_i^{\mathrm{tgt}}, \hat{y}_i^{\mathrm{tgt}}), \\
\mathcal{L}_{\mathrm{total}} &= \lambda_{\mathrm{sup}}\mathcal{L}_{\mathrm{src}} + \lambda_{\mathrm{unsup}}\mathcal{L}_{\mathrm{tgt}}, 
\end{aligned}
\label{eq:total}
\end{equation}
where $\mathcal{B}_{\mathrm{src}}$ and $\mathcal{B}_{\mathrm{tgt}}$ denote the source and selected target mini-batches, respectively. 
$\mathbf{p}_i^{\mathrm{src}}$ and $\mathbf{p}_i^{\mathrm{tgt}}$ are the student softmax predictions for source and target instances, respectively, $y_i^{\mathrm{src}}$ is the ground-truth source label,  $\hat{y}_i^{\mathrm{tgt}}$ is the pseudo-label assigned by the teacher for target instance $i$, and $w_i$ is the consistency weight for the selected target instance $i$. $\mathrm{CE}(\cdot,\cdot)$ denotes the cross-entropy loss. The coefficients $\lambda_{\mathrm{sup}}$ and $\lambda_{\mathrm{unsup}}$ control the relative weights of the supervised and unsupervised terms. For model selection, we monitor the fraction of target instances exceeding the confidence threshold.

\section{Experimental Results}
\label{sec:exp}
\myparagraph{Datasets.}
We evaluate our method on three public H\&E nuclei classification datasets: CoNSeP~\cite{graham2019hover}, BRCA-M2C~\cite{abousamra2023topology, abousamra2021MCSpatNet}, and PanopTILs~\cite{liu2024panoptic}, using their official splits.

\textbf{CoNSeP} is a colon cancer nuclei segmentation and classification
dataset with 1000$\times$1000 patches at 40$\times$ magnification and has 27 training images and 14 for testing. The original annotations include 7 cell types. \textbf{BRCA-M2C} is a breast cancer nuclei detection and classification dataset with patches of approximately 500$\times$500 at 20$\times$ magnification. We use 80 images for training, 10 for validation, and 30 for testing. The dataset provides 3 cell classes. \textbf{PanopTILs} is also a breast cancer nuclei segmentation and classification dataset with 1024$\times$1024 patches at 40$\times$ magnification. There are 1709 images for training and 1317 images for testing. Its label space contains 8 cell types.

\begin{figure*}[!htbp]
        \centering
        \includegraphics[width=\textwidth]{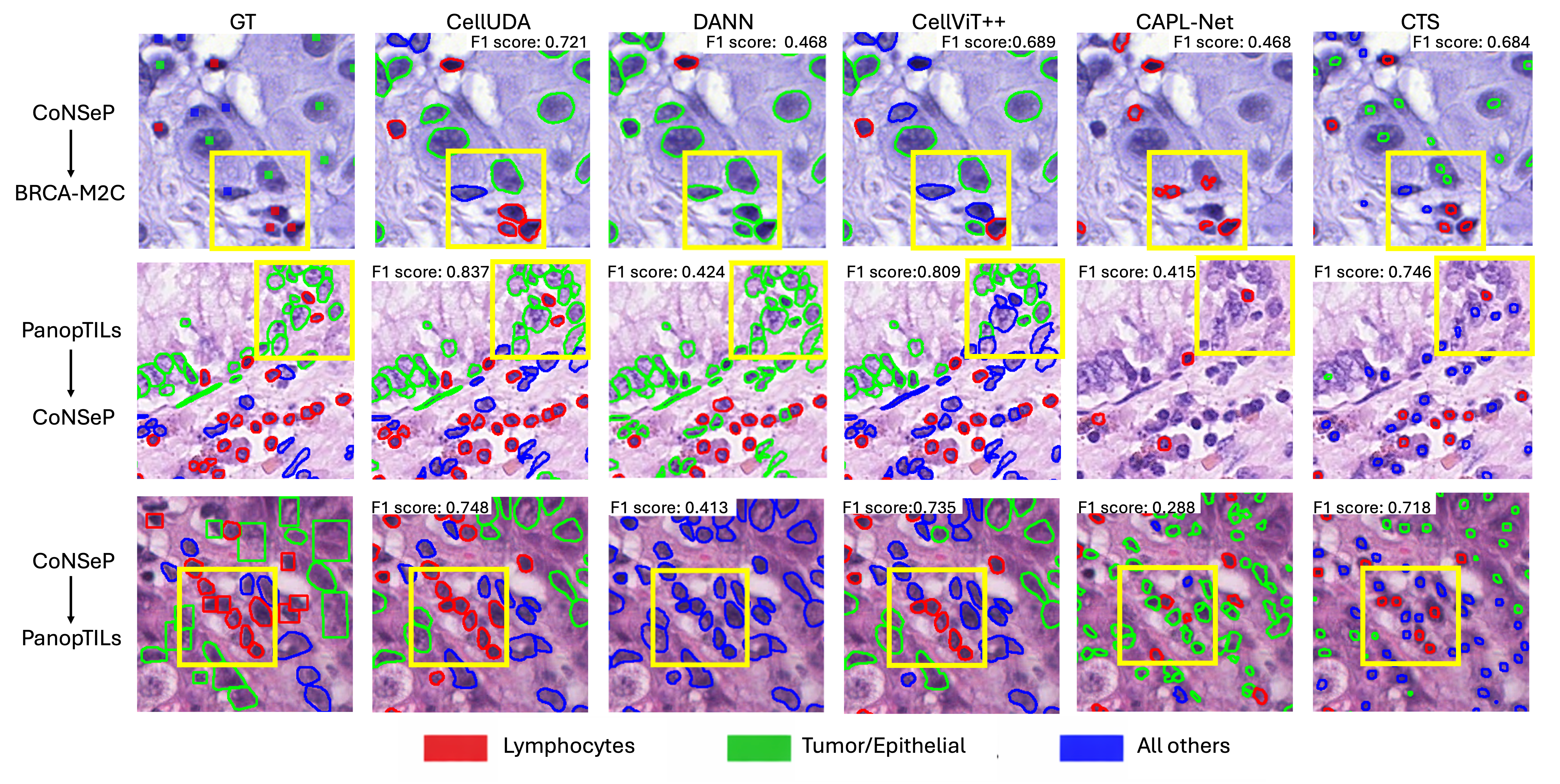}
        \caption{Qualitative comparison of cell classification results under domain shift. From left to right: ground truth, CellUDA, DANN, CellViT++ without domain adaptation, CAPL-Net, and CTS. The yellow boxes highlight representative regions where baseline methods suffer from incorrect cell-type predictions, whereas CellUDA preserves more accurate cell identities and achieves closer agreement with the ground truth. Mean of macro F1 scores is annotated in the figure for quantitative comparison.}
        \label{fig:qualitative}
\end{figure*}
\subsection{Adaptation Performance}
\label{sec:performance}

\myparagraph{Experimental Setup.}
CellUDA operates as a plug-and-play adaptation module on top of a pretrained CellViT++ classifier. For the image encoder, we adopt SAM-H trained for nuclei segmentation on PanNuke~\cite{gamper2019pannuke}, as CellViT++ reports consistently stronger performance with this backbone. Given the robust cross-domain segmentation performance of CellViT++, we focus on evaluating cross-tissue cell-type classification by adapting the pretrained classifier across the three datasets described above. To ensure comparability, we rescale all images to 40$\times$ magnification and pad them to the same size. We then harmonize the labels into a shared label space, as evaluation is only well-defined across common classes. The detailed mapping is provided in the supplementary material. To ensure a fair and consistent comparison between CellUDA and other methods, we follow the same evaluation protocol as HoVer-Net and CellViT++~\cite{graham2019hover, horst2026cellvit++}. 

For a fair comparison, all domain adaptation baselines are implemented using the pretrained CellViT++-SAM-H backbone. Although CAPL-Net was originally developed with HoVer-Net, we reimplemented it with CellViT++ to isolate the effect of the domain adaptation strategy from backbone differences. The substantially lower source-only performance of HoVer-Net compared with CellViT++ further indicates that evaluations with different backbones may be confounded by backbone capability rather than adaptation effectiveness, as also illustrated by the qualitative comparison in the supplementary. 

For DANN, we employ a gradient reversal layer between the SAM-H image encoder and the domain discriminator. To stabilize training, only the last four encoder layers are progressively unfrozen and updated, while the other layers remain frozen. 

All experiments are conducted on a single NVIDIA RTX A5000 GPU under the same preprocessing pipeline, classifier architecture (hidden dimension 512), and hyperparameters across all transfer settings, except for DANN, CTS, and CAPL-Net, which are run on a single NVIDIA RTX A6000 GPU due to the higher memory requirements for updating the SAM-H image encoder. We report results on four cross-tissue transfer settings: CoNSeP$\rightarrow$BRCA-M2C, BRCA-M2C$\rightarrow$CoNSeP, PanopTILs$\rightarrow$CoNSeP, and CoNSeP$\rightarrow$PanopTILs. For fair evaluation, we repeat each transfer setting 5 times with different random seeds and report their mean$\pm$std of the F1 score for all our experiments. For ablation studies, we perform controlled experiments where we vary only the factor under ablation while keeping other settings fixed.

\begin{table*}[!htbp]
\caption{Ablation studies of the pseudo-label consistency weight and augmentation level. A checkmark indicates that the corresponding module is enabled. Here, $w$ denotes the pseudo-label consistency weight, and e-aug. denotes embedding-level augmentation. When $w$ is disabled, pseudo-labels are selected solely using a hard confidence threshold. When e-aug. is disabled, image-level augmentation is used.
C=CoNSeP, B=BRCA-M2C, and P=PanopTILs.}
\label{tab:ablation_modules}
\small
\centering
\setlength{\tabcolsep}{20pt}
\begin{tabular}{cccccc}
\toprule
\textbf{$w$} & e-aug. & \textbf{C$\rightarrow$B} & 
\textbf{B$\rightarrow$C} & \textbf{P$\rightarrow$C} & 
\textbf{C$\rightarrow$P} \\

\midrule

\multicolumn{2}{c}{} &
\multicolumn{4}{c}{\textbf{(A) Training time (s) 
% \scalebox{0.6}
{$\downarrow$}}} \\
\cmidrule(lr){3-6}
&
&
2228$\pm$276 &
1989$\pm$205 &
2512$\pm$573 &
100327$\pm$4202 \\

&
$\checkmark$ &
\textbf{830$\pm$197} &
1112$\pm$89 &
3694$\pm$152 &
1102$\pm$55 \\

$\checkmark$ &
&
7509$\pm$1595&
41307$\pm$1730 &
34099$\pm$4496 &
6979$\pm$927 \\

$\checkmark$ &
$\checkmark$ &
849$\pm$54 &
\textbf{897$\pm$54} &
\textbf{1002$\pm$135} &
\textbf{863$\pm$28} \\
\midrule

\multicolumn{2}{c}{} &
\multicolumn{4}{c}{\textbf{(B) Peak GPU memory (MiB) 
% \scalebox{0.6}
{$\downarrow$}}} \\
\cmidrule(lr){3-6}
&
&
10760 &
10760 &
10760 &
10768 \\

&
$\checkmark$ &
\textbf{2766} &
\textbf{2766} &
\textbf{2766} &
\textbf{2791} \\

$\checkmark$ &
&
11795 &
11795 &
11795 &
11795 \\

$\checkmark$ &
$\checkmark$ &
3076 & 3076 & 3096 & 3072 \\
\midrule

\multicolumn{2}{c}{} &
\multicolumn{4}{c}{\textbf{(C) 
Macro F1 
% \scalebox{0.6}
{$\uparrow$}}} \\
\cmidrule(lr){3-6}

&
&
0.714$\pm$0.013 &
0.814$\pm$0.004 &
0.818$\pm$0.008 &
0.721$\pm$0.005 \\

&
$\checkmark$ &
0.719$\pm$0.003 &
0.815$\pm$0.004 &
0.830$\pm$0.004 &
0.748$\pm$0.001 \\

$\checkmark$ &
&
0.708$\pm$0.009&
0.815$\pm$0.002 &
0.770$\pm$0.019 &
\textbf{0.749$\pm$0.005} \\

$\checkmark$ &
$\checkmark$ &
\textbf{0.721$\pm$0.005} &
\textbf{0.816$\pm$0.002} &
\textbf{0.837$\pm$0.005} &
0.748$\pm$0.004 \\
\bottomrule
\end{tabular}
\end{table*}

\myparagraph{Implementation Details.}
We train for up to 800 epochs using AdamW (learning rate $3\times10^{-4}$, $\beta=(0.85,0.9)$, weight decay $10^{-4}$), with batch size 256 and classifier dropout 0.1. The learning rate follows exponential decay with $\gamma=0.995$. Teacher parameters are updated with EMA ($\alpha=0.999$). For pseudo-label supervision, we use a confidence threshold  $\tau=0.99$. We use $T=3$ weakly augmented views with weak augmentation intensity $\kappa_w=0.10$, and apply strong augmentation with intensity $\kappa_s=0.15$. Early stopping monitors the proportion of instances whose confidence exceeds the threshold with a patience of 20 epochs. When early stopping is triggered, we keep the current checkpoint, without rollback to the historical best.

We compare CellUDA with three representative UDA baselines, DANN~\cite{ganin2016domain}, CTS~\cite{WU2025107763}, and CAPL-Net~\cite{li2022domain}. DANN is a general UDA baseline that performs adversarial feature alignment between source and target domains. CTS and CAPL-Net are UDA methods for histopathology images. CTS employs teacher--student collaboration for cross-domain adaptation, and CAPL-Net combines feature alignment with self-training. We also compare to source-supervised zero-shot evaluation, i.e. without domain adaptation, and to target-supervised training, which acts as an upper bound. As shown in Table~\ref{tab:table1} and Figure~\ref{fig:qualitative}, CellUDA consistently achieves the highest macro F1 score among all UDA methods across all transfer settings. It also outperforms the zero-shot baseline and approaches the fully supervised upper bound.

Although CTS achieves a lower macro F1 score than the zero-shot baseline, it improves per-class F1 scores for several classes in certain transfer settings. DANN and CAPL-Net, however, exhibit substantial performance degradation across all transfer settings. 

Interestingly, CAPL-Net consists of two training stages: a feature alignment stage followed by a self-training stage. We observe that the feature alignment stage causes a significant performance drop, while the subsequent self-training stage partially recovers it. Nevertheless, the final performance still remains below the source-only baseline, suggesting that the performance degradation introduced during the feature alignment stage cannot be fully compensated by the subsequent self-training stage. This trend is consistent with our hypothesis that explicit cross-domain feature alignment may introduce negative transfer in cell-type classification, and also aligns with the limitation discussed in the original CAPL-Net paper, where the authors acknowledge that their method may experience performance degradation under certain cross-domain adaptation scenarios.

In contrast, CellUDA consistently improves performance across all transfer settings, demonstrating that embedding-level self-training without explicit cross-domain feature alignment provides a more robust adaptation strategy for cross-domain cell-type classification.

\subsection{Ablation Studies}
We conduct comprehensive ablation studies to evaluate the individual contributions of our two main components: consistency-weighted pseudo-labeling and embedding-space augmentation. Additionally, we analyze hyperparameter sensitivity.

\subsubsection{Component Analysis}
\label{sec:component_ablation}
As shown in Table~\ref{tab:ablation_modules}, the complete CellUDA configuration, which incorporates both modules—pseudo-label consistency weight and embedding-level augmentation—provides the best overall trade-off between computational efficiency and predictive performance. In particular, embedding-level augmentation substantially reduces training time and GPU memory consumption compared with image-level augmentation, while the consistency weight generally improves adaptation performance and stability.

\myparagraph{Pseudo-Label Consistency Weight.} We investigate the effect of using the pseudo-label consistency weight $w$. The motivation is that, at the early stage of adaptation, cells whose predictions are highly sensitive to augmentations are more likely to be associated with noisy pseudo-labels. Therefore, assigning lower weights to these uncertain cells can mitigate confirmation bias.
As shown in Table~\ref{tab:ablation_modules}, using the consistency weight generally leads to more stable adaptation and achieves better predictions across all our transfer settings. This indicates that the proposed weighting scheme helps the model exploit reliable pseudo-labels while suppressing potentially noisy ones, thereby improving adaptation performance.

\myparagraph{Augmentation Strategy.} We ablate the choice of augmentation space by comparing image-level augmentation with embedding-level augmentation. Image-level augmentation applies perturbations to input patches before feature extraction, following strategies used in CellViT++. In contrast, embedding-level augmentation directly perturbs extracted cell embeddings. Details of image-level augmentation settings are provided in the supplementary.
From Table~\ref{tab:ablation_modules}, embedding-level augmentation is superior to image-level augmentation in terms of prediction performance, convergence time, and memory consumption.

\subsubsection{Hyperparameter Sensitivity}
\label{sec:hyperparameter_analysis}
In the supplementary material, we include ablation studies on the hyperparameters: number of weakly augmented views, pseudo-label confidence threshold, and augmentation intensities. The results show that our proposed method is not sensitive to different hyperparameter settings, except for the confidence threshold, which is expected since it determines which pseudo-labels are selected for training, directly affecting the balance between label quality and training data quantity. 
\section{Conclusion}
\label{sec:con}
In this work, we address cross-domain cell-type classification in histopathology, where performance often degrades under domain shift. We propose CellUDA, an unsupervised domain adaptation framework that operates directly on cell embeddings. Across multiple public datasets, CellUDA consistently improves over source-supervised only training and achieves performance close to target-supervised training. Ablation studies further demonstrate the necessity of the pseudo-label consistency weight and embedding-level augmentation, as well as the robustness of our method to different hyperparameter choices. Overall, our results suggest that carefully designed embedding-level consistency regularization achieves effective cross-domain adaptation for cell-type classification. In future work, we will extend the framework to fine-grained cell typing under long-tailed class distributions.

\subsubsection*{Acknowledgments} 

This work was partially supported by grants NSF CCF-2144901, NIH R01NS143143, and R01CA297843.

% \clearpage
{
    \small
    \bibliographystyle{ieeenat_fullname}
    \bibliography{main}
}

\clearpage
\section{Supplementary}
\subsection{Robustness Analysis of CellViT++}
We compare the detection performance of the pretrained CellViT++ and the fine-tuned CellViT++. As shown in Table~\ref{tab:detect}, the pretrained CellViT++ demonstrates robust cross-domain detection performance. Moreover, fine-tuning yields only marginal improvements in detection performance, which motivates our choice to use a frozen segmentation module. 

\begin{table}[!htbp]
\caption{Detection performance of CellViT++ under different strategies.}
\label{tab:detect}
\centering
\begin{tabular}{llccc}
\toprule
Dataset & Strategy & F1 & Prec. & Rec. \\
\midrule
CoNSeP
& Pretrained & 0.754 & 0.750 & \textbf{0.759} \\
& Fine-tuned & \textbf{0.770} & \textbf{0.798} & 0.744 \\
\midrule
BRCA-M2C
& Pretrained & 0.817 & 0.778 & 0.860 \\
& Fine-tuned & -- & -- & -- \\
\midrule
PanopTILs
& Pretrained & \textbf{0.766} & \textbf{0.742} & 0.793 \\
& Fine-tuned & \textbf{0.766} & 0.734 & \textbf{0.800} \\
\bottomrule
\end{tabular}
\end{table}

\subsection{Label Harmonization} The three datasets we used have different cell-type annotations. When CoNSeP or PanopTILs is used as the source dataset, the original labels are mapped into four training classes: Epithelial, Stromal, Lymphocytes, and Others. This harmonized label space preserves the major cell-type distinctions while enabling consistent source training across datasets, whereas BRCA-M2C retains its native three-class label space. For evaluation, all predictions and annotations are converted into the three BRCA-M2C classes, as detailed in Table~\ref{tab:label_mapping}.

\begin{table}[!htbp]
\caption{Label mapping used for training and evaluation.}
\label{tab:label_mapping}
\centering
\begin{tabular}{lll}
\toprule
\textbf{Original} &
\textbf{Training} &
\textbf{Evaluation} \\
\midrule

\multicolumn{3}{c}{\textbf{CoNSeP}} \\
\midrule
Healthy Epithelial
& Epithelial
& Epithelial \\
Dysplastic Epithelial
& Epithelial
& Epithelial \\
Fibroblast
& Stromal
& All others \\
Muscle
& Stromal
& All others \\
Endothelial
& Stromal
& All others \\
Inflammatory
& Lymphocytes
& Lymphocytes \\
Other
& Others
& All others \\

\midrule
\multicolumn{3}{c}{\textbf{PanopTILs}} \\
\midrule
Cancer Epithelium
& Epithelial
& Epithelial \\
Normal Epithelium
& Epithelial
& Epithelial \\
TILs Cell
& Lymphocytes
& Lymphocytes \\
Active TILs Cell
& Lymphocytes
& Lymphocytes \\
Stromal Cell
& Stromal
& All others \\
Active Stromal Cell
& Stromal
& All others \\
Other Cell
& Others
& All others \\
Unknown
& Others
& All others \\
\bottomrule
\end{tabular}
\end{table}

\subsection{Qualitative Comparison of Backbones} 
\begin{figure}[!htbp]
    \centering
    \includegraphics[width=\linewidth]{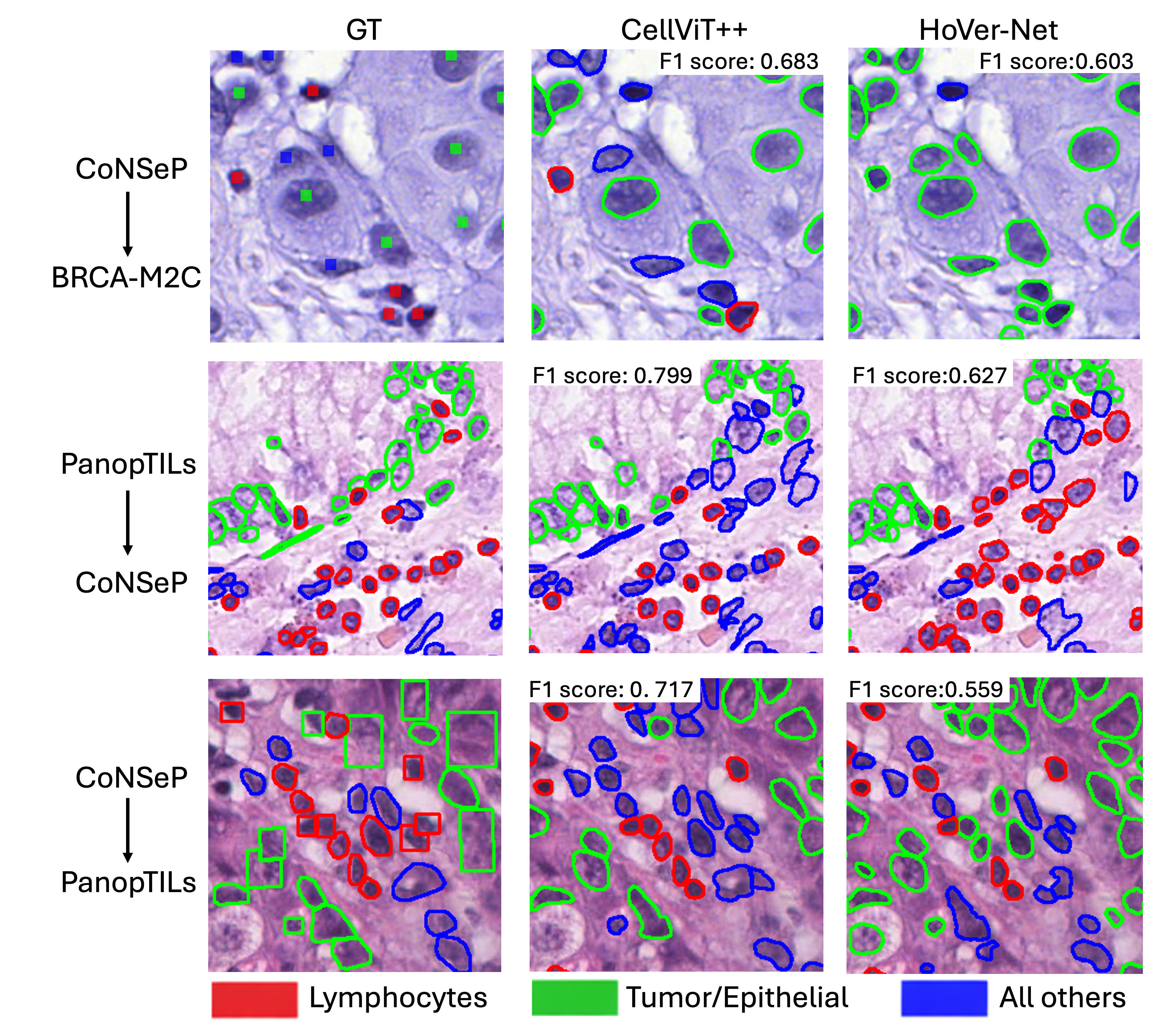}
    \caption{Qualitative comparison of target-domain cell classification results. From left to right: ground truth, CellViT++, and HoVer-Net. CellViT++ achieves better cell classification. The macro F1 scores are annotated for quantitative comparison.}
    \label{fig:hovernet_qualitative}
\end{figure}

To investigate the impact of backbone selection on domain adaptation evaluation, we provide a qualitative comparison between HoVer-Net and CellViT++ under source-only evaluation. As shown in Figure~\ref{fig:hovernet_qualitative}, CellViT++ produces more reliable cell classification results compared with HoVer-Net. This observation supports our choice of using CellViT++-SAM-H for all baselines, avoiding performance differences caused by backbone architectures rather than adaptation strategies.

\subsection{Image-Level Augmentation Design} 
The image-level augmentation design follows the augmentation settings used in CellViT and CellViT++, with minor modifications. Specifically, we omit random cropping and elastic transformations to avoid overly aggressive perturbations that may destabilize model training. Following the weak-to-strong augmentation strategy introduced in SelfAdapt, we construct weak and strong views using the same general design principle. 

The weak augmentation consists only of basic geometric transformations, including random 90-degree rotation, horizontal flipping, and vertical flipping. The strong augmentation applies image degradation and appearance perturbations, including downscaling, blurring, Gaussian noise, color jittering, superpixel perturbation, and zoom blur, with the exact parameters listed in Table~\ref{tab:image_aug}. Since our goal is to compare image-level augmentation with embedding-level augmentation, we retain this established weak-to-strong image augmentation design. 

\begin{table}
\caption{Image-level augmentation settings in ablation study. }
\label{tab:image_aug}
\centering
\begin{tabular*}{\columnwidth}{@{\extracolsep{\fill}}lll@{}}
\toprule
\bfseries View & \bfseries Operation & \bfseries Parameters \\
\midrule
Weak & 90-degree rotation & $p=0.5$ \\
Weak & Horizontal flipping & $p=0.5$ \\
Weak & Vertical flipping & $p=0.5$ \\
\midrule
Strong & Downscaling &
\begin{tabular}[t]{@{}l@{}}
$p=0.15$ \\
scale$_{\min}=0.5$ \\
scale$_{\max}=0.5$
\end{tabular} \\
Strong & Blurring &
\begin{tabular}[t]{@{}l@{}}
$p=0.2$ \\
blur limit $=10$
\end{tabular} \\
Strong & Gaussian noise &
\begin{tabular}[t]{@{}l@{}}
$p=0.25$ \\
variance limit $=50$
\end{tabular} \\
Strong & Color jitter &
\begin{tabular}[t]{@{}l@{}}
$p=0.2$ \\
brightness $=0.25$ \\
contrast $=0.25$ \\
saturation $=0.1$ \\
hue $=0.05$
\end{tabular} \\
Strong & Superpixels &
\begin{tabular}[t]{@{}l@{}}
$p=0.1$ \\
$p_{\mathrm{replace}}=0.1$ \\
$n_{\mathrm{segments}}=200$ \\
max size $=$ patch$/2$
\end{tabular} \\
Strong & Zoom blur &
\begin{tabular}[t]{@{}l@{}}
$p=0.1$ \\
max factor $=1.05$
\end{tabular} \\
\bottomrule
\end{tabular*}
\end{table}

To ensure practicality, for image-level augmentation, the number of iterations per adaptation epoch is determined by the smaller domain, with an equal number of samples randomly drawn from the larger domain. All other ablation settings follow the same source-domain-driven sampling protocol. We further compare the two sampling strategies and find that switching to smaller-domain-driven sampling changes macro F1 by less than 1\%, while reducing training time by approximately sixfold. This indicates that the sampling strategy has little effect on adaptation performance but a substantial impact on computational efficiency.

\subsection{CellUDA Hyperparameters} To study the impact of different hyperparameter settings on CellUDA, we evaluate the number of weakly augmented views $T$, the pseudo-label confidence threshold $\tau$, and the weak and strong augmentation intensities $\kappa_w$ and $\kappa_s$. 

Overall, CellUDA is insensitive to the evaluated hyperparameters, while the confidence threshold has a more noticeable effect on adaptation performance. Detailed results for each hyperparameter are presented below.

\myparagraph{Number of Weakly Augmented Views.}
We first study the impact of the number of weakly augmented views by varying $T \in \{1, 3, 5\}$. Overall, all three choices yield comparable prediction performance as shown in Table~\ref{tab:ablation_weak_views}. From an efficiency perspective, $T=3$ provides the most stable convergence and typically requires about one quarter of the training iterations compared with $T \in \{1,5\}$.
\begin{table}[!htbp]
\caption{Ablation study on the number of weak views $T$.}
\label{tab:ablation_weak_views}
\centering
\setlength{\tabcolsep}{5pt}
\begin{tabular}{lccc}
\toprule
\textbf{Transfer} & $\mathbf{T=1}$ & $\mathbf{T=3}$ & $\mathbf{T=5}$ \\
\midrule
C$\rightarrow$B &
0.715$\pm$0.003 &
\textbf{0.721$\pm$0.005} &
0.719$\pm$0.004 \\
B$\rightarrow$C &
0.819$\pm$0.004 &
{0.816$\pm$0.002} &
\textbf{0.820$\pm$0.004} \\

P$\rightarrow$C &
\textbf{0.838$\pm$0.004} &
0.837$\pm$0.005 &
0.834$\pm$0.005 \\

C$\rightarrow$P &
0.730$\pm$0.004 &
\textbf{0.748$\pm$0.004} &
0.733$\pm$0.002 \\
\bottomrule
\end{tabular}
\end{table}

\myparagraph{Pseudo-Label Confidence Threshold.}
We further study the effect of the pseudo-label confidence threshold by evaluating values in \{0.8, 0.9, 0.99\}. From Table~\ref{tab:ablation_confidence_threshold}, a threshold of $0.99$ yields the best performance across most settings because a stricter threshold improves pseudo-label precision and mitigates confirmation bias during the initial stage of self-training, which eventually leads to better adaptation.
\begin{table}[!htbp]
\caption{Ablation study on confidence threshold $\tau$.}
\label{tab:ablation_confidence_threshold}
\centering
\setlength{\tabcolsep}{5pt}
\begin{tabular}{lccc}
\toprule
\textbf{Transfer} & $\boldsymbol{\tau=0.8}$ & $\boldsymbol{\tau=0.9}$ & $\boldsymbol{\tau=0.99}$ \\
\midrule
C$\rightarrow$B &
0.701$\pm$0.002 &
0.709$\pm$0.004 &
\textbf{0.721$\pm$0.005} \\
B$\rightarrow$C &
0.804$\pm$0.002 &
0.812$\pm$0.003 &
\textbf{0.816$\pm$0.002} \\
P$\rightarrow$C &
0.840$\pm$0.002 &
\textbf{0.844$\pm$0.003} &
0.837$\pm$0.005 \\
C$\rightarrow$P &
0.730$\pm$0.001 &
0.731$\pm$0.003 &
\textbf{0.748$\pm$0.004} \\
\bottomrule
\end{tabular}
\end{table}

\myparagraph{Augmentation Intensity.}
Finally, we ablate the weak and strong embedding-level augmentation intensities, $\kappa_w$ and $\kappa_s$, respectively. As shown in Table~\ref{tab:ablation_weak_aug} and Table~\ref{tab:ablation_strong_aug}, $\kappa_w=0.10$ yields the most reliable teacher predictions, while $\kappa_s=0.15$ provides sufficiently strong perturbations to regularize the student without introducing excessive noise. 

\begin{table}[!ht]
\caption{Ablation study on weak augmentation intensity $\kappa_w$.}
\label{tab:ablation_weak_aug}
\centering
\setlength{\tabcolsep}{5pt}
\begin{tabular}{lccc}
\toprule
\textbf{Transfer} &
$\mathbf{\kappa_w=0.08}$ &
$\mathbf{\kappa_w=0.10}$ &
$\mathbf{\kappa_w=0.12}$ \\
\midrule
C$\rightarrow$B &
0.718$\pm$0.004 &
\textbf{0.721$\pm$0.005} &
0.717$\pm$0.004 \\
B$\rightarrow$C &
0.817$\pm$0.002 &
{0.816$\pm$0.002} &
\textbf{0.818$\pm$0.002} \\
P$\rightarrow$C &
\textbf{0.837$\pm$0.005} &
\textbf{0.837$\pm$0.005} &
0.835$\pm$0.006 \\
C$\rightarrow$P &
0.729$\pm$0.004 &
\textbf{0.748$\pm$0.004} &
0.730$\pm$0.006 \\
\bottomrule
\end{tabular}
\end{table}

\begin{table}[!ht]
\caption{Ablation study on strong augmentation intensity $\kappa_s$.}
\label{tab:ablation_strong_aug}
\centering
\setlength{\tabcolsep}{5pt}
\begin{tabular}{lccc}
\toprule
\textbf{Transfer} &
$\mathbf{\kappa_s=0.125}$ &
$\mathbf{\kappa_s=0.15}$ &
$\mathbf{\kappa_s=0.175}$ \\
\midrule
C$\rightarrow$B &
\textbf{0.722$\pm$0.002} &
0.721$\pm$0.005 &
0.719$\pm$0.003 \\
B$\rightarrow$C &
0.817$\pm$0.004 &
{0.816$\pm$0.002} &
\textbf{0.818$\pm$0.002} \\
P$\rightarrow$C &
0.837$\pm$0.006 &
\textbf{0.837$\pm$0.005} &
0.835$\pm$0.005 \\
C$\rightarrow$P &
0.730$\pm$0.003 &
\textbf{0.748$\pm$0.004} &
0.731$\pm$0.004 \\
\bottomrule
\end{tabular}
\end{table}

\subsection{Visualization of Cell-Instance Embeddings}
\begin{figure*}[!t]
    \centering
    \includegraphics[width=\linewidth]{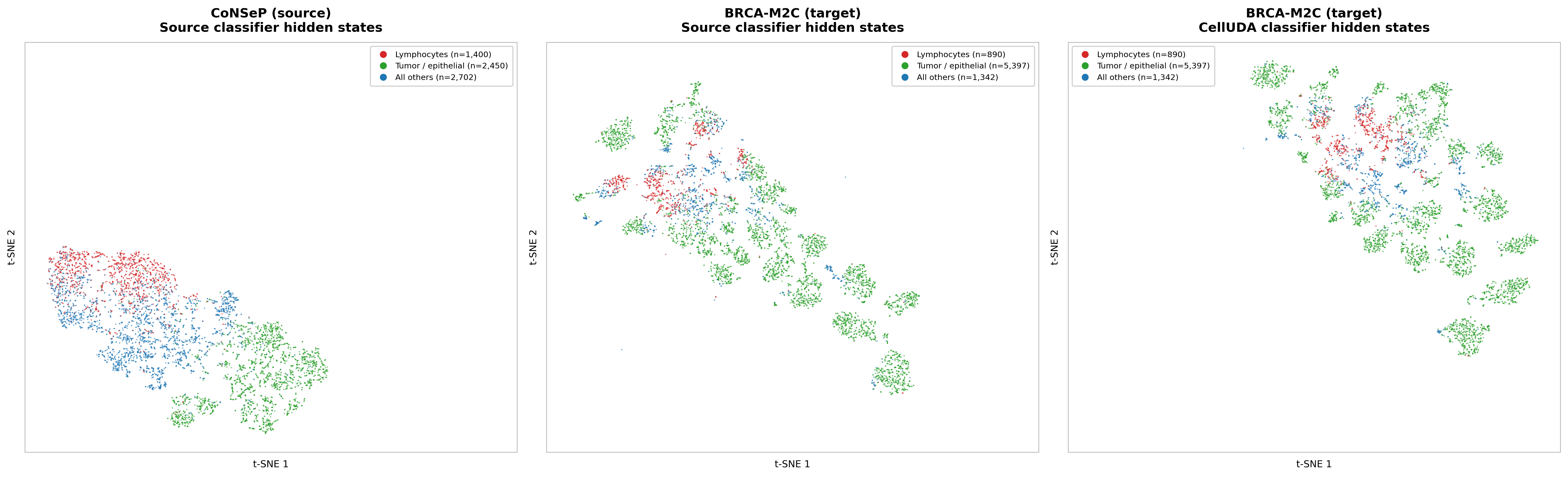}
    \caption{Joint t-SNE visualization of 512-dimensional classifier hidden states for the CoNSeP$\rightarrow$BRCA-M2C transfer setting. From left to right: hidden states of CoNSeP cells from the source-trained classifier, hidden states of BRCA-M2C cells from the source-trained classifier, and hidden states of the same BRCA-M2C cells from the CellUDA-adapted classifier. All points are colored by ground-truth cell type.}
    \label{fig:consep-brca-tsne}
\end{figure*}
To investigate the embedding-space characteristics underlying cross-domain cell classification, we visualize the cell representations in the CoNSeP$\rightarrow$BRCA-M2C transfer setting. For visualization, the 512-dimensional classifier hidden states are jointly reduced to 50 dimensions using PCA and subsequently projected to two dimensions using t-SNE with perplexity 15 and cosine distance.

As shown in Figure~\ref{fig:consep-brca-tsne}, the source-domain representations already exhibit substantial intra-class heterogeneity and considerable overlap between different cell types, rather than forming compact and well-separated class clusters. Under domain shift, this structure becomes further degraded, with the target representations produced by the source-trained classifier showing even weaker class separation. These observations suggest that explicit class-wise feature alignment may be difficult in this setting, since the underlying class-conditional distributions are neither compact nor cleanly separated. Enforcing cross-domain alignment could therefore distort the existing discriminative structure. CellUDA instead avoids explicit feature alignment and directly adapts the classifier on frozen cell embeddings. The improved separation observed after adaptation is consistent with this design choice.

\end{document}